\documentclass[letterpaper]{article} 
\usepackage[preprint]{aaai2027}  
\usepackage[hyphens]{url}  
\usepackage{graphicx} 
\usepackage{natbib}  
\usepackage{caption} 
\usepackage{algorithm}
\usepackage{algorithmic}

\usepackage{newfloat}
\usepackage{listings}
\DeclareCaptionStyle{ruled}{labelfont=normalfont,labelsep=colon,strut=off} 
\floatstyle{ruled}
\newfloat{listing}{tb}{lst}{}
\floatname{listing}{Listing}

\usepackage{booktabs}
\usepackage{amsmath}
\usepackage{amsfonts}
\usepackage{amssymb}
\usepackage{multirow}

\title{Where and How Far: Geometry-Aware Completion for Amodal Segmentation}
\author{
    Xinyue Chen, Jiayuan Huang, Chao Wang, Chengan Che,\\
    Sophia Tsoka, Luis C. Garcia-Peraza-Herrera
}
\affiliations{
    Department of Informatics, King's College London, UK\\
    \{xinyue.1.chen, jiayuan.1.huang, chao.wang, chengan.che, sophia.tsoka, luis\_c.garcia\_peraza\_herrera\}@kcl.ac.uk
}

\begin{document}

\maketitle

\begin{abstract}
Amodal segmentation, which aims to predict the complete object mask covering both visible and occluded regions, is important for understanding full object structure and spatial extent in complex scenes. Direct amodal prediction is under-constrained, since the visible observation is consistent with many complete shapes. Recent completion-first methods alleviate this ambiguity by synthesizing the whole-object appearance using generative priors, but provide little explicit geometry for where the object could continue and where completion could stop. We observe that occluded regions attach to specific segments of the visible contour and vary widely in extent, so neither uniform nor fixed-range expansion can recover them. Guided by this analysis, we propose \textbf{GEODE}, a \textbf{GEO}metry-aware completion-first framework that makes geometry explicit during both object completion and mask \textbf{DE}coding through a two-stage proposal-and-anchoring design. During object completion, GEODE generates the whole-object shape jointly with appearance to capture variable extents, and uses the shape to guide appearance synthesis. During mask decoding, it predicts a positive-boundary map marking the visible-contour segments where the object continues behind an occluder and conditions amodal mask prediction on it. Without COCO-A supervision, our completion-only model achieves state-of-the-art zero-shot performance, with the largest gain on KINS invisible mIoU ($+14.75$~pp). Adapted to COCO-A alone, GEODE improves invisible mIoU by $2.15$, $3.04$, and $2.57$~pp on COCO-A, BSDS-A, and KINS, respectively, over the strongest evaluated baseline on each benchmark. Overall, GEODE shows that a generative whole-object proposal and an explicit positive-boundary map provide complementary evidence for recovering occluded objects.
\end{abstract}

\begin{links}
    \link{Code}{https://github.com/visurg-ai/GEODE}
\end{links}

\section{Introduction}
\label{sec:intro}

Inferring the complete physical extent of objects from partially occluded observations remains a key challenge in robust scene understanding and robotic perception~\cite{yang2026holopart,ozguroglu2024pix2gestalt,gao2023coarse,li20222d,li2016amodal,zhu2017semantic}. This capability is critical across a spectrum of high-stakes applications, from collision avoidance in autonomous driving~\cite{sekkat2024amodalsynthdrive,breitenstein2022amodal,qi2019kins} to seamless digital-physical interactions in augmented reality~\cite{ao2025open,xu2024amodal} and safe clinical deployment of medical robotics~\cite{shi2025amodal}, where accurately anticipating hazardous anatomical structures hidden beneath surgical instruments or overlapping tissue is of paramount importance~\cite{ho2026seeing}. Amodal segmentation formalizes this perceptual ability by requiring a model to predict the full object mask, including both visible and occluded regions.

Despite its significance, amodal segmentation remains formidably challenging due to severe data limitations and fundamental geometric ambiguities. First, amodal datasets~\cite{zhu2017semantic,qi2019kins,mohan2022amodal,follmann2019learning} are several orders of magnitude smaller than conventional segmentation datasets~\cite{lin2014microsoft}, and expert annotations for occluded parts are inherently subjective, often conflicting when depicting regions with complex shapes and large occlusions~\cite{zhu2017semantic}. Second, predicting invisible geometry is an inherently ill-posed and under-constrained problem. That is, a single visible mask can be physically consistent with multiple plausible occluded regions. Consequently, accurate occlusion reasoning is severely hindered by substantial shape ambiguity. Scarcity of real-world annotations is alleviated in recent state-of-the-art methods that leverage generative models and synthetic data. For example, pix2gestalt~\cite{ozguroglu2024pix2gestalt} utilizes a synthetic dataset and a conditional latent diffusion model to hallucinate whole-object appearances, while SDAmodal~\cite{zhan2024amodal} exploits a pretrained Stable Diffusion~\cite{rombach2022high} model as a feature extractor to harness large-scale generative priors.

However, as these generative approaches are primarily optimized for RGB appearance realism and texture continuity, they inherently entangle underlying shape with color and texture and overlook the fundamental role of object boundaries in occlusion reasoning (Sec.~\ref{sec:motivating_analysis}). These limitations leave two coupled geometric questions unresolved: where the object could continue behind an occluder, and how far the completion should extend. As occluded regions are physically anchored to specific segments of the visible contour, identifying these segments (positive boundary, Figure~\ref{fig:boundary_cues}) reveals the direction of expansion, thereby significantly constraining the vast space of plausible amodal completions. Depth information provides ordered geometric evidence that can help distinguish positive boundaries and explicitly guide the accurate expansion of the segmentation mask to the occluded region. However, identifying these segments alone does not determine how far completion should extend, because completion extent varies widely. This motivates an explicit shape representation that carries extent information.

In view of the above, we propose GEODE, a geometry-aware completion-first framework with a two-stage proposal-and-anchoring design. GEODE makes geometry explicit at both stages in complementary roles. During object completion, it jointly denoises a signed-distance-field (SDF) shape state with whole-object appearance to form a globally coherent proposal that represents variable completion extent, and uses the evolving shape estimate to guide appearance synthesis. During mask decoding, it uses a predicted positive-boundary map to anchor the completion proposal to the corresponding visible-contour segments. By combining a generative whole-object proposal with this predicted positive-boundary map, our design reduces the model's reliance on appearance alone. We refer to the completion-only model, evaluated without downstream amodal supervision, as \emph{GEODE-Comp}, and reserve \emph{GEODE} for the full two-stage model trained with COCO-A supervision. Our contributions are summarized as follows:

\begin{itemize}
    \item \textbf{Empirical Analysis.} We provide an analysis showing that occluded regions are not uniformly distributed, but instead attach to a localized subset of the visible contour that can be predicted from geometry, while the extent varies widely. We further show that an explicit SDF preserves this extent information under latent compression more effectively than appearance-only or binary states.

    \item \textbf{GEODE Framework.} We propose a geometry-aware completion-first framework in which the complete shape is generated jointly with appearance rather than represented only implicitly in RGB. Amodal decoding is then conditioned on the predicted positive-boundary map, which anchors the whole-object proposal to the visible contour.

    \item \textbf{State-of-the-Art Performance.} We show that GEODE-Comp sets a new zero-shot state of the art in invisible-region mIoU across COCO-A, BSDS-A, and KINS (and overall amodal mIoU on COCO-A and BSDS-A).
\end{itemize}

\section{Related Work}
\label{sec:related}

Amodal segmentation predicts full object masks covering both visible and occluded regions, studied across instance~\cite{li2016amodal}, semantic~\cite{zhu2017semantic}, and panoptic~\cite{mohan2022amodal} levels. Closely related, amodal completion refers either to mask-level completion from visible masks~\cite{ling2020variational,zheng2021visiting,zhan2024amodal}, appearance-level synthesis~\cite{bowen2021oconet,xu2024amodal,ozguroglu2024pix2gestalt}, or joint scene de-occlusion~\cite{zhan2020self}. Earlier supervised methods~\cite{chen2023amodal,li2024gin,ling2020variational,sun2022amodal,xiao2021amodal,gao2023coarse} often rely on category-specific shape priors (e.g.,~\cite{xiao2021amodal,gao2023coarse}), limiting zero-shot transfer. Recent foundation-model methods~\cite{ozguroglu2024pix2gestalt,liu2025samba,tai2025segment} instead leverage large pretrained backbones and synthetic data for cross-dataset generalization without target amodal supervision.

\subsection{Completion-First Amodal Segmentation}

A recent and effective paradigm for amodal segmentation is completion-first amodal segmentation, where the model first reconstructs the whole object from its visible region and then derives the amodal mask from the synthesized whole object. Specifically, pix2gestalt~\cite{ozguroglu2024pix2gestalt} is a representative completion-first method. It adopts a conditional latent diffusion model to synthesize whole-object appearance from partial observations and then obtains amodal masks from the synthesized completion. Related to this paradigm, \citet{ao2025open} further explore open-world amodal appearance completion and introduce a training-free framework that combines language-guided object localization, occlusion analysis, and diffusion-based inpainting to complete objects specified by flexible text queries.

\subsection{Diffusion Priors and Geometry-Aware Occlusion Reasoning}

Diffusion models~\cite{ho2020denoising,song2021score} have become powerful generative priors for image synthesis. Latent diffusion models~\cite{rombach2022high} further improve efficiency by performing denoising in the latent space of a pretrained autoencoder and support flexible conditioning mechanisms for image generation, inpainting, and other synthesis tasks. These properties make diffusion models attractive for amodal completion, where the goal is to generate plausible invisible regions under occlusion. Existing methods use diffusion priors either to synthesize whole-object appearance~\cite{ozguroglu2024pix2gestalt} or to provide pretrained features for mask prediction~\cite{zhan2024amodal}. However, plausible appearance completion does not necessarily guarantee accurate amodal mask prediction, especially when the task requires precise reasoning about where the object should continue.

Occlusion reasoning is inherently geometric, depending not only on object appearance but also on scene layout, boundaries, relative depth, and structural continuity. Recent depth foundation models~\cite{yang2024depth,yang2024depthv2,lin2026depthv3} provide geometry-aware representations that generalize across diverse scenes. In this work, we use complementary geometric representations at the two stages: an explicit shape state represents complete shape and extent during diffusion-based completion, while a positive-boundary predictor converts frozen depth features into a compact positive-boundary cue for mask decoding.

Closely related to our boundary-and-shape formulation, Active Boundary~\cite{hong2026active} predicts active occlusion boundaries to guide expansion and retrieves class-conditioned shape priors, whereas DBNet~\cite{zhang2025dbnet} combines depth-feature fusion with boundary attention for mask refinement. Unlike these approaches, GEODE generates whole-object RGB--SDF proposals without a class-specific shape bank and explicitly predicts a positive-boundary map to anchor these proposals. While DiffAtlas~\cite{zhang2025diffatlas} jointly diffuses images and SDF masks, it targets direct medical segmentation without explicit shape-to-appearance modulation.

\section{Motivating Analysis}
\label{sec:motivating_analysis}

Previous amodal completion infers an object's full extent from its visible part. We argue that this framing misses a fundamental structural property of the task: occluded regions are not uniformly distributed around the visible object, but extend in specific directions and by varying amounts. Through two observations, we establish (i) that the occluded region attaches to a subset of the visible contour, which can be predicted from geometry features, and (ii) that an appearance-only completion lacks continuous distance representations that preserve extent information under spatial compression.

\subsection{Occluded Regions Attach to Specific Contour Segments That Can Be Predicted From Geometry}
\label{ob:1}

Let $m_v,m_a\in\{0,1\}^{H\times W}$ denote the visible and amodal masks, with $m_v\leq m_a$, and let $m_o=m_a\setminus m_v$ denote the occluded region. We write $\partial m_v$ for the visible contour. At the analysis resolution $256\times256$, we define the positive boundary as $b^+=\partial m_v\cap\mathrm{Dilate}(m_o,4)$ and the remaining visible contour as $b^-=\partial m_v\setminus b^+$. Thus, $b^+$ specifies the contour segments to which $m_o$ attaches. Because RGB values have no ordered front-back semantics, local RGB contrast cannot by itself determine occlusion order. Relative depth provides such an ordered cue.

On COCO-A, $b^+$ occupies only $45.0\%$ of the visible contour on average. The occluded region attaches through a limited contour subset rather than arising from uniform expansion around the entire visible object. Correctly locating $b^+$ is consequently important for deciding where completion may continue.

\begin{figure}[t]
  \centering
  \includegraphics[
    width=\linewidth,
    trim=0.65cm 8cm 9.6cm 2.5cm,
    clip
    ]{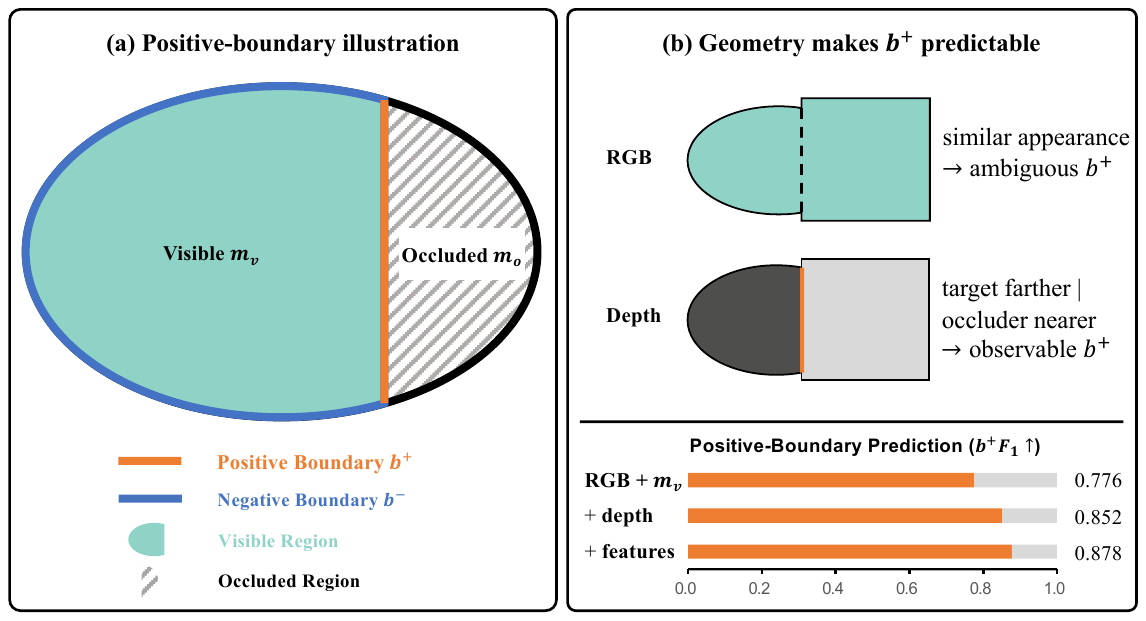}
  \caption{Positive-boundary localization. The target and occluder are shown with the same RGB. Local RGB contrast does not determine their front-back order, whereas depth provides an ordered cue for identifying the visible-contour segments $b^+$ where the target continues behind the occluder.}
  \label{fig:boundary_cues}
\end{figure}

The ground-truth positive boundary is unavailable at inference. We train the same supervised predictor to recover $b^+$ from the image and $m_v$ with varying geometry evidence: none, the depth descriptor derived from Depth Anything 3 (DA3)~\cite{lin2026depthv3}, or frozen DA3 intermediate features. We evaluate $b^+$ with boundary-tolerant F1 at a two-pixel tolerance. Formal definitions are provided in Appendices~\ref{sec:supp_obs1} and~\ref{sec:supp_obs2_metrics}.

On the COCO-A validation split, the baseline without geometric input achieves $0.776$ $b^+$ F1, whereas the explicit DA3 depth descriptor reaches $0.852$ and frozen DA3 intermediate features further improve this to $0.878$. While the gain from the depth descriptor supports the value of depth-derived ordering cues, the additional $2.6$~pp improvement from intermediate features may reflect both geometric detail and dense contextual information rather than pure depth ordering alone. A broader comparison of DA3 with alternative representations is provided in Appendix~\ref{sec:supp_encoder_zoo}.

\subsection{An Explicit SDF Preserves Shape Extent Under Latent Compression}
\label{ob:2}

$b^+$ identifies where completion may attach, but it does not determine how far the expansion continues. For $p\in b^+$, the local extent $e(p)=\mathrm{dist}(p,\partial m_a)$ has a median of $11$px and a $90$th percentile of $55$px on COCO-A, showing that a fixed expansion from $b^+$ cannot recover the occluded region. We therefore infer a spatially varying yet globally coherent complete-shape proposal rather than extend each point independently. A controlled diagnostic in Appendix~\ref{sec:supp_error_isolation} further shows that providing ground-truth $b^+$ largely alleviates wrong-direction expansion but still leaves substantial overshoot past the far amodal boundary.

Completion models such as pix2gestalt~\cite{ozguroglu2024pix2gestalt} already provide a whole-object appearance prior by conditioning RGB diffusion on spatial VAE encodings of the input image and $m_v$, together with a global CLIP embedding. However, $m_v$ describes only the observed silhouette, the CLIP embedding is global and non-spatial, and an RGB-only denoising objective does not require the latent state to encode the complete shape explicitly. As a result, geometry cues may be present in the appearance latent, but only in a representation entangled with color and texture.

To analyze the representational gap, we construct three states for the same whole-object training instance at the common $32\times32$ latent resolution:
$z_0^x=s\mathcal{E}(x_{\mathrm{tar}}),\;
z_0^{\mathrm{bin}}=\mathcal{P}(m_a),\;
z_0^s=\gamma\mathcal{P}\!\left(\mathrm{SDF}(m_a)\right)$,
where $x_{\mathrm{tar}}$ is the whole-object appearance target, $\mathcal{E}$ is the frozen VAE encoder, $\mathcal{P}$ is $8\times$ average pooling, and $s$ and $\gamma$ are the appearance- and shape-channel scale factors. We use the deterministic posterior mean rather than a sampled VAE latent, thereby isolating representational content from VAE sampling noise. At each $p\in b^+$, a ridge regressor predicts $e(p)$ from the four-channel appearance latent, whereas the single-channel binary and SDF states are evaluated directly.

Two representational limits emerge (see Appendix~\ref{sec:supp_obs3}). First, the appearance state $z_0^x$ recovers $e(p)$ substantially more weakly than an explicit shape channel, suggesting that an RGB-only state carries complete geometry only implicitly, entangled with color and texture. We next ask which explicit shape representation is suitable for the latent bottleneck. A binary amodal mask only indicates whether each location belongs to the object. Its local value saturates (i.e., $1$) once a latent cell lies entirely inside the object, regardless of how far it is from the boundary, whereas the pooled SDF keeps varying with distance to the amodal contour. This motivates using an SDF as the explicit shape representation during completion.

\section{Method}
\label{sec:method}

\subsection{Problem Definition}

Given an RGB image $x \in \mathbb{R}^{H \times W \times 3}$ and the visible mask $m_v \in \{0,1\}^{H \times W}$ of a target object, our goal is to predict its amodal mask $m_a \in \{0,1\}^{H \times W}$, covering both visible and occluded regions. The amodal mask can be written as $m_a = m_v \cup m_o$, where $m_o \in \{0,1\}^{H \times W}$ denotes the mask of the occluded object part. The task is formulated as $\hat{m}_a \approx f_\theta(x,m_v)$, where $\hat{m}_a$ is the predicted amodal mask and $f_\theta$ denotes the amodal segmentation model.

\subsection{Method Overview}

\begin{figure*}[t]
\centering
\includegraphics[width=\textwidth]{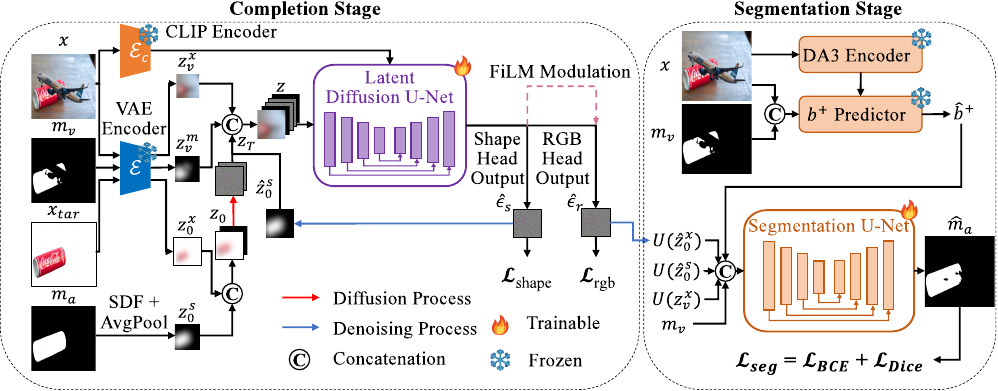}
\caption{Overview of GEODE. Completion Stage (left): Given the input image $x$ and visible mask $m_v$, a CLIP image encoder ($\mathcal{E}_c$) and a VAE encoder produce the conditioning signals. An amodal signed distance field is pooled to form the latent shape target $z_0^s$. The diffusion U-Net denoises the joint target $[z_0^x;\,z_0^s]$ with an RGB head and a shape head. Shape features modulate the RGB head through FiLM, allowing the evolving structural representation to guide appearance synthesis. Segmentation Stage (right): A frozen predictor converts DA3 features into the positive-boundary probability map $\hat b^+$. A U-Net decoder combines the $K$-step RGB--shape completion latent with the observed-image latent, $m_v$, and $\hat b^+$ to predict the amodal mask $\hat m_a$.}
\label{fig:framework}
\end{figure*}

As shown in Figure~\ref{fig:framework}, GEODE follows a proposal-and-anchoring pipeline. First, the disentangled completion module denoises a complete SDF shape channel jointly with the appearance latent, and the shape estimate guides appearance synthesis at every denoising step (Sec.~\ref{sec:disentangle}). Second, a supervised positive-boundary predictor $P_+$ predicts $\hat b^+$. The mask decoder combines this map with the completion proposal, the image latent, and $m_v$ to predict the amodal mask directly (Sec.~\ref{sec:geometry}). The training objectives are described in Sec.~\ref{sec:training}. The completion stage can also operate independently as GEODE-Comp: without COCO-A supervision, it extracts an amodal mask by thresholding non-white pixels in the decoded whole-object RGB.

\subsection{Disentangled Completion}
\label{sec:disentangle}

This stage produces a globally coherent whole-object proposal that makes complete shape explicit. Motivated by Sec.~\ref{ob:2}, we augment the appearance latent with a signed-distance-field (SDF) shape channel and denoise the two jointly, so the evolving shape estimate can guide appearance synthesis. Here \emph{disentanglement} refers to separating shape from appearance across the latent state and output heads while still denoising them jointly.

Concretely, the completion module is built on a pretrained image-conditioning latent diffusion model~\cite{ozguroglu2024pix2gestalt}. Let $\mathcal{E}$ and $\mathcal{D}$ denote the pretrained VAE encoder and decoder. Given an occluded image $x$ and its corresponding whole-object appearance target $x_{\mathrm{tar}}$, we encode the latter as $z_0^x=s\mathcal{E}(x_{\mathrm{tar}})$, where $s$ is the pretrained latent scale factor. We represent the corresponding complete structure by a signed distance field $\mathrm{SDF}(m_a)$ that is positive inside the amodal mask, negative outside, and normalized by the mask height. We construct the shape latent $z_0^s=\gamma\mathcal{P}\bigl(\mathrm{SDF}(m_a)\bigr)$, $\gamma=4$. The joint clean target is $z_0=[z_0^x;\,z_0^s]$. The SDF provides a spatial target for the complete shape, which is inferred jointly with appearance from $(x,m_v)$.

Following the standard diffusion forward process, we sample a timestep $t$ and Gaussian noise $\epsilon=[\epsilon^r;\,\epsilon^s]$ and form $z_t=\sqrt{\bar{\alpha}_t}\,z_0+\sqrt{1-\bar{\alpha}_t}\,\epsilon$, where $\bar{\alpha}_t$ is the cumulative noise schedule. We encode the occluded image and visible mask as spatial conditions $z_v^x$ and $z_v^m$, and obtain the image-level condition $e_{\mathrm{clip}}=\mathcal{E}_c(x)$ from a frozen CLIP image encoder $\mathcal{E}_c$. A shared U-Net backbone produces a feature map $h_t$. Two output heads then predict shape and appearance noise:
\begin{equation}
\begin{split}
h_s &= H_s(h_t),\; \hat{\epsilon}_s=W_s(h_s),\; (a_f,b_f)=W_f(h_s),\\
\hat{\epsilon}_r &= H_r\bigl((1+a_f)\odot h_t+b_f\bigr).
\end{split}
\end{equation}
Here, $H_s$ and $W_s$ form the shape head, $W_f$ predicts the scale residual $a_f$ and shift $b_f$ used for feature-wise linear modulation (FiLM)~\cite{perez2018film}, and $H_r$ denotes the RGB head. During completion training, with probability $0.5$, we feed a detached one-step estimate of $z_0^s$ back to the U-Net as shape self-conditioning~\cite{chen2023analog}.

The shape head is computed first and modulates the appearance head through FiLM, so appearance is synthesized conditioned on the current shape estimate. The shape channel is part of the joint diffusion state: it is refined with appearance and carried across denoising steps by shape self-conditioning, so it also conditions generation at inference.

At inference, both latent components are sampled jointly from Gaussian noise by a $K$-step DDIM reverse process, producing the RGB latent $\hat z_0^x$ and the SDF shape channel $\hat z_0^s$. The sampled RGB and shape components form a whole-object completion proposal for the mask decoder. The shape channel provides explicit structural evidence rather than serving directly as the final segmentation output. The RGB component is decoded for visualization: $\hat{x}_{\mathrm{tar}}=\mathcal{D}(\hat{z}^{x}_0/s)$.

\subsection{Positive-Boundary-Guided Mask Decoding}
\label{sec:geometry}

The completion stage provides a whole-object proposal conditioned on $x$ and $m_v$. This conditioning anchors the proposal to the visible portion of the target object, but generative plausibility does not guarantee that its occluded region attaches to the correct contour segments. Following Secs.~\ref{ob:1} and~\ref{ob:2}, we combine this proposal with a predicted positive-boundary map that explicitly localizes the relevant contour segments.

Given $x$, a frozen DA3 encoder~\cite{lin2026depthv3} first extracts $g=\Phi_{\mathrm{geo}}(x)$. A supervised positive-boundary predictor $P_+$ then combines $g$ with $x$ and $m_v$ to produce
\begin{equation}
\hat b^+=P_+(x,m_v,g)\in[0,1]^{H\times W}.
\end{equation}
$P_+$ is trained on the positive-boundary target defined in Sec.~\ref{sec:motivating_analysis}, then frozen during segmentation adaptation.

We also encode the observed image as $z_v^x=s\mathcal{E}(x)$ to retain direct appearance evidence that need not be reproduced exactly by the generative proposal. Let $U(\cdot)$ denote bilinear alignment to the decoder resolution. The decoder input is
\begin{equation}
\begin{split}
u_0={}&[U(\hat z_0^x);\,U(\hat z_0^s);\,U(z_v^x);\,m_v;\,\hat b^+],\\
p_a={}&D_{\mathrm{seg}}(u_0).
\end{split}
\end{equation}
Thus, $u_0$ has $11$ channels. These inputs play complementary roles: $(\hat z_0^x,\hat z_0^s)$ provides a global appearance-and-shape proposal, $z_v^x$ preserves observed appearance, $\hat b^+$ provides a local positive-boundary constraint, and $m_v$ identifies the known object region. For each completion sample $j$, we obtain a binary amodal mask $\hat m_a=\mathbb{I}[\sigma(p_a^{(j)})>\tau]$, where $\tau=0.5$. Multi-sample aggregation is detailed in Appendix~\ref{supp:inference}. Ground-truth $b^+$ is used only to train $P_+$.

\subsection{Training Objectives}
\label{sec:training}

GEODE is optimized in two stages. The first stage trains the disentangled completion model on paired occluded and whole-object images. Before the second stage, we train the positive-boundary predictor from Sec.~\ref{ob:1} on COCO-A and freeze it as $P_+$. Its positive-boundary objective is the sum of class-balanced BCE and soft Dice losses within a narrow visible-contour band, then the predictor is frozen. The second stage freezes the completion model and trains the positive-boundary-guided decoder for amodal segmentation. In the first stage, both noise components use the standard $\epsilon$-prediction objective, $\mathcal{L}_{\mathrm{rgb}}=\mathbb{E}\,\|\epsilon_{r}-\hat\epsilon_{r}\|_2^2$ and $\mathcal{L}_{\mathrm{shape}}=\mathbb{E}\,\|\epsilon_{s}-\hat\epsilon_{s}\|_2^2$. To preserve the SDF sign structure in image space, we recover the clean shape estimate $\hat z_0^s=(z_t^s-\sqrt{1-\bar\alpha_t}\,\hat\epsilon_s)/\sqrt{\bar\alpha_t}$. We bilinearly upsample $\hat z_0^s$ from $32\times32$ to the $256\times256$ resolution of $m_a$ and then apply a sigmoid to obtain $\hat m_s$, giving an auxiliary loss $\mathcal{L}_{\mathrm{aux}}=\mathcal{L}_{\mathrm{Dice}}(\hat m_s,m_a)+\xi\mathcal{L}_{\mathrm{BCE}}(\hat m_s,m_a)$. The complete first-stage objective is
\begin{equation}
\mathcal{L}_{\mathrm{comp}}
=\mathcal{L}_{\mathrm{rgb}}
+\lambda_s\mathcal{L}_{\mathrm{shape}}
+\lambda_a\bar\alpha_t\mathcal{L}_{\mathrm{aux}}.
\end{equation}
Weighting the auxiliary term by $\bar\alpha_t$ reduces its influence when the clean shape estimate is unreliable at high noise levels. We use $\lambda_s=1$, $\lambda_a=0.5$, and $\xi=0.5$.

In the second stage, the decoder predicts the amodal probability map $\sigma(p_a)$ and is supervised directly by $m_a$. We optimize a weighted BCE together with soft Dice,
\begin{equation}
\mathcal{L}_{\mathrm{seg}}
=\mathcal{L}_{\mathrm{BCE}}^{w}(p_a,m_a)
+\lambda_d\mathcal{L}_{\mathrm{Dice}}(\sigma(p_a),m_a),
\end{equation}
where $\lambda_d=1$. During this stage, only the segmentation decoder is optimized. The decoder receives the final latent produced by the same $K$-step DDIM process used at evaluation, so it learns from an aligned sampled proposal without adapting the generative prior to COCO-A.

\section{Experiments}
\label{sec:experiments}

\begin{table*}[t]
\centering
\small
\setlength{\tabcolsep}{5pt}
\begin{tabular}{lccccccc}
\toprule
\multirow{2}{*}{Method}
& \multirow{2}{*}{Zero-shot}
& \multicolumn{2}{c}{COCO-A}
& \multicolumn{2}{c}{BSDS-A}
& \multicolumn{2}{c}{KINS} \\
\cmidrule(lr){3-4} \cmidrule(lr){5-6} \cmidrule(lr){7-8}
&
& Amodal & Invisible
& Amodal & Invisible
& Amodal & Invisible \\
\midrule
pix2gestalt$^*$~\cite{ozguroglu2024pix2gestalt} & $\checkmark$ & 81.75 & 52.22 & 82.42 & 55.97 & 74.08 & 22.62 \\
Xu et al.$^*$~\citeyearpar{xu2024amodal} & $\checkmark$ & 72.74 & 21.11 & 71.31 & 20.05 & 84.38 & 14.45 \\
Ao et al.$^*$~\citeyearpar{ao2025open} & $\checkmark$ & 59.32 & 23.35 & 59.93 & 25.53 & 61.31 & 11.49 \\
Tuning-Free$^*$~\cite{lee2026tuning} & $\checkmark$ & 70.89 & 3.98 & 68.83 & 3.20 & \textbf{84.66} & 7.73 \\
GEODE-Comp (ours) & $\checkmark$ & \textbf{83.93} & \textbf{54.98} & \textbf{84.24} & \textbf{56.08} & 75.91 & \textbf{37.37} \\
\midrule
C2F-Seg$^*$~\cite{gao2023coarse} & & 80.53 & 51.40 & 77.92 & 46.73 & 87.53 & 42.96 \\
SDAmodal$^*$~\cite{zhan2024amodal} & & 90.73 & 71.65 & 88.09 & 66.05 & 91.61 & 47.00 \\
SAMBA$^\dagger$~\cite{liu2025samba} & & 84.92 & 57.80 & 79.61 & 56.00 & 84.34 & 50.71 \\
GEODE (ours) & & \textbf{91.61} & \textbf{73.80} & \textbf{89.15} & \textbf{69.09} & \textbf{92.12} & \textbf{53.28} \\
\bottomrule
\end{tabular}
\caption{Quantitative comparison with previous methods. We report amodal and invisible mIoU on three datasets, grouped by supervision setting. GEODE-Comp consists only of our completion stage and obtains its mask by thresholding, without COCO-A supervision. GEODE is the full two-stage model adapted with COCO-A amodal annotations, so its BSDS-A and KINS columns measure cross-dataset transfer. Results marked with $\dagger$ are reproduced by us under the same evaluation protocol. Results marked with $*$ are evaluated with official code or checkpoints. Best result within each group is in bold.}
\label{tab:comparison}
\end{table*}

\subsection{Experimental Setup}

\paragraph{Datasets.}
We train the whole-object completion model on the pix2gestalt occlusion dataset~\cite{ozguroglu2024pix2gestalt} ($837$K synthetically occluded and whole-object image pairs) and evaluate downstream amodal segmentation on three real-world benchmarks. COCO-A~\cite{zhu2017semantic} is our main benchmark: $5{,}000$ COCO~\cite{lin2014microsoft} images split $2{,}500/1{,}250/1{,}250$ for training, validation, and testing. We further report on the BSDS-A~\cite{zhu2017semantic} $200$-image and KINS~\cite{qi2019kins} $7{,}517$-image test splits. Inputs are resized to $256\times256$. GEODE-Comp runs only the SDF-guided completion stage on the pix2gestalt occlusion dataset, and GEODE additionally trains $P_+$ and the mask decoder on COCO-A only, so BSDS-A and KINS results measure cross-dataset transfer.

\paragraph{Evaluation metrics.}
Following prior work~\cite{ozguroglu2024pix2gestalt,zhan2024amodal}, we report dataset-level mean IoU (mIoU). Amodal mIoU is computed as $\sum_i|\hat M_{a,i}\cap M_{a,i}|/\sum_i|\hat M_{a,i}\cup M_{a,i}|$. Because this score can be dominated by the visible region, we also report invisible mIoU on the occluded region $M_{\mathrm{inv},i}=M_{a,i}\setminus M_{v,i}$ following SDAmodal~\cite{zhan2024amodal}, computed as $\sum_i|\hat M_{\mathrm{inv},i}\cap M_{\mathrm{inv},i}|/\sum_i|\hat M_{\mathrm{inv},i}\cup M_{\mathrm{inv},i}|$ with $\hat M_{\mathrm{inv},i}=\hat M_{a,i}\setminus M_{v,i}$.

\paragraph{Implementation details.}
GEODE is trained in two stages on $2$ NVIDIA A100 GPUs with AdamW and an effective batch size of $128$. Stage~1 fine-tunes the completion model on the pix2gestalt dataset for $10$ epochs (lr $1\times10^{-5}$, $100$-step linear warm-up). Stage~2 trains the mask decoder on COCO-A for $25$ epochs (lr $1\times10^{-4}$, warm-up then cosine decay). Both training and evaluation build the decoder input with the same $K=8$ deterministic DDIM steps ($\eta=0$, guidance scale $3$). At test time, we generate three completion samples per target object, each initialized with an independent draw of Gaussian noise. Complete training configurations, evaluation instances, RGB thresholds, EMA settings, and three-sample aggregation details are provided in Appendix~\ref{supp:impl} and our code repository.

\subsection{Performance Comparison}

\begin{figure*}[t]
\centering
\includegraphics[width=0.88\textwidth]{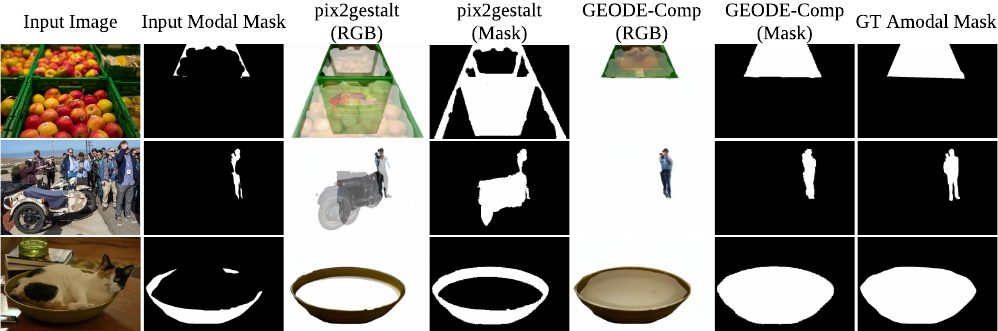}
\caption{Qualitative comparison with completion-first pix2gestalt. We visualize both completed object appearance and the RGB-thresholded amodal mask. All samples are from COCO-A~\cite{zhu2017semantic}.}
\label{fig:completion}
\end{figure*}

\paragraph{Zero-shot evaluation.}
As shown in Table~\ref{tab:comparison}, GEODE-Comp outperforms the baseline pix2gestalt~\cite{ozguroglu2024pix2gestalt} on COCO-A by $2.18$~pp and $2.76$~pp in amodal and invisible mIoU, respectively. On KINS, where objects are heavily truncated street-scene instances, GEODE-Comp achieves a larger improvement of $14.75$~pp in invisible mIoU over pix2gestalt. These gains show that explicit complete-shape priors help most in heavily occluded domains. Qualitatively (Figure~\ref{fig:completion}), pix2gestalt tends to over- or under-extend the completed appearance, and these errors are inherited by its thresholded mask. GEODE-Comp produces more accurate masks with the help of the explicit shape representation.

\begin{figure*}[t]
  \centering
  \includegraphics[width=0.88\textwidth]{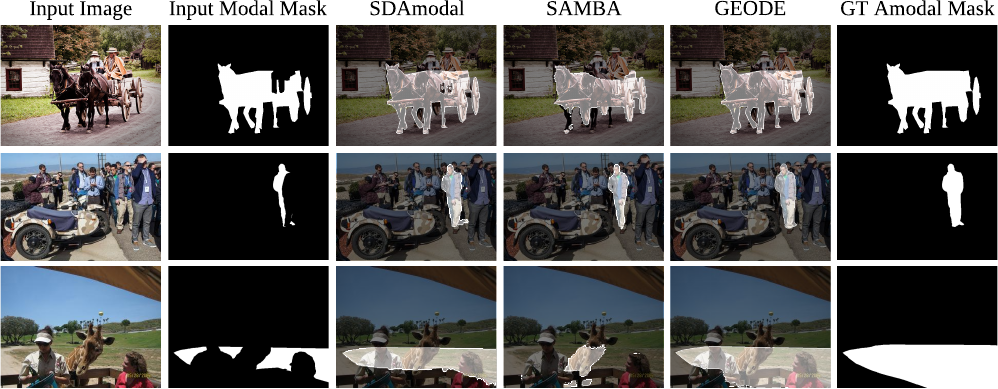}
  \caption{Qualitative comparison with COCO-A-adapted methods. Amodal masks predicted by SDAmodal, SAMBA, and our GEODE on COCO-A~\cite{zhu2017semantic}.}
  \label{fig:adaptation}
\end{figure*}

\paragraph{Supervised adaptation.}
When adapted to COCO-A using amodal annotations, GEODE achieves $91.61$ amodal mIoU and $73.80$ invisible mIoU, surpassing SDAmodal~\cite{zhan2024amodal} which uses Stable Diffusion~2.1~\cite{rombach2022high} as its feature extractor. On the unseen test sets (Table~\ref{tab:comparison}), GEODE achieves $89.15$ amodal mIoU and $69.09$ invisible mIoU on BSDS-A, improving over SDAmodal by $1.06$ and $3.04$~pp, respectively, and $92.12$ amodal mIoU and $53.28$ invisible mIoU on KINS, with gains of $0.51$ and $6.28$~pp. The gains are also reflected qualitatively: as shown in Figure~\ref{fig:adaptation}, GEODE expands the visible mask toward the positive-boundary side, the physically plausible direction of occlusion reasoning, producing more accurate amodal predictions.

\subsection{Analysis}

\paragraph{Ablation of core components.}
Starting from the completion-only baseline ($81.75/52.22$), adding the SDF branch improves amodal/invisible mIoU by $2.18/2.76$~pp, indicating that explicit shape modeling benefits completion. Adding the mask decoder gives a larger gain ($+3.28/\!+\!5.46$~pp over the baseline), and pairing it with the SDF branch reaches $86.29/59.19$, showing the benefit of adapting the completion representation to mask prediction. Further introducing the predicted $\hat b^+$ input yields the largest jump, lifting the RGB-only decoder to $90.63/72.21$ and the full model to $91.61/73.80$ ($+5.32/\!+\!14.61$~pp over the SDF-and-decoder variant), demonstrating the benefit of explicit boundary evidence for correcting location errors in the generative proposal. Finally, comparing the last two rows shows that adding the SDF branch on top of the decoder and predicted $\hat b^+$ still improves performance by $+0.98/\!+\!1.59$~pp, confirming its complementary value within the full system. Note that Table~\ref{tab:core_components} evaluates the SDF-guided completion stage as a unified module; component-level completion ablations such as FiLM versus concatenation are provided in Appendix~\ref{supp:film_vs_concat}.

\begin{table}[tb]
\centering
\setlength{\tabcolsep}{3pt}
\begin{tabular}{ccc cc}
\toprule
SDF branch & Mask decoder & Pred. $\hat b^+$ & Amodal & Invisible \\
\midrule
           &            &            & 81.75 & 52.22 \\
\checkmark &            &            & 83.93 & 54.98 \\
           & \checkmark &            & 85.03 & 57.68 \\
\checkmark & \checkmark &            & 86.29 & 59.19 \\
           & \checkmark & \checkmark & 90.63 & 72.21 \\
\checkmark & \checkmark & \checkmark & \textbf{91.61} & \textbf{73.80} \\
\bottomrule
\end{tabular}
\caption{Ablation of core components on COCO-A (mIoU, \%). Masks in the top two rows are read directly from the completion model via thresholding, and the rest from the learned decoder. Best in bold.}
\label{tab:core_components}
\end{table}

\paragraph{Is the generative proposal necessary for amodal decoding?}
Since the learned decoder and predicted $\hat b^+$ account for most of the gain in Table~\ref{tab:core_components}, we evaluate a no-completion variant where the decoder receives only $(x, m_v, \hat b^+)$ without the completion latent $[U(\hat z_0^x);\,U(\hat z_0^s)]$. Removing the generative proposal drops performance from $91.61/73.80$ to $85.92/67.03$ amodal/invisible mIoU, confirming that it provides extent evidence unrecoverable from $(x,m_v,\hat b^+)$ alone.

\paragraph{Why predict $b^+$ instead of fusing geometry features?}
The key design choice is the interface between the geometry model and the mask decoder. Raw DA3 features are rich but describe the entire scene, leaving the decoder to identify the task-relevant directions from a high-dimensional tensor. Instead, predicted $b^+$ provides the single observable quantity identified by our motivating analysis as one interpretable channel. To control for both DA3 pretraining and visible-mask conditioning, we compare our predicted $\hat b^+$ interface against a DA3 feature-adaptation baseline conditioned on the same visible mask $m_v$ (detailed in Appendix~\ref{sec:supp_geometry_interface}). GEODE with $\hat b^+$ achieves $91.61/73.80$ amodal/invisible mIoU versus $90.93/73.31$ for the adapted DA3 features, improving both metrics and providing explicit attachment cues.

\section{Conclusion}
\label{sec:conclusion}

We present GEODE, a geometry-aware proposal-and-anchoring framework for amodal segmentation. By jointly denoising an explicit SDF shape channel with whole-object appearance and anchoring mask decoding with a depth-derived positive-boundary map $\hat b^+$, GEODE explicitly addresses both how far completion should extend and where it should attach. Experiments show that GEODE-Comp and GEODE achieve strong performance on COCO-A, BSDS-A, and KINS.

\section*{Acknowledgments}
The authors acknowledge the use of resources provided by the Isambard-AI National AI Research Resource (AIRR) under project [0261-7726-9226-1]~\cite{mcintosh2024isambard}. Isambard-AI is operated by the University of Bristol and is funded by the UK Government's Department for Business, Innovation, Science and Trade (DBIST) via UK Research and Innovation; and the Science and Technology Facilities Council [ST/AIRR/I-A-I/1023].

\bibliography{aaai2027}

\clearpage
\appendix
\renewcommand{\thefigure}{S\arabic{figure}}
\setcounter{figure}{0}
\renewcommand{\thetable}{S\arabic{table}}
\setcounter{table}{0}
\renewcommand{\theequation}{S\arabic{equation}}
\setcounter{equation}{0}
\renewcommand{\thelisting}{S\arabic{listing}}
\setcounter{listing}{0}

\section*{Appendix}

This appendix provides extended implementation, analysis, and experimental details supporting the main paper. Appendix~\ref{supp:impl} documents reproducibility settings, network architectures, training objectives, three-sample inference aggregation, runtime, and pre-processing code (supporting Secs.~\ref{sec:method} and~\ref{sec:experiments}). Appendix~\ref{supp:analysis} presents the full definitions, statistics, encoder comparisons, and controlled diagnostics behind our motivating analysis (supporting Sec.~\ref{sec:motivating_analysis}). Appendix~\ref{supp:exp} reports additional experimental ablations justifying key design choices (supporting Sec.~\ref{sec:experiments}).

\section{Implementation, Training, and Inference Details}
\label{supp:impl}

\subsection{Reproducibility, Checkpoints, and Evaluation Cohorts}
\label{supp:repro}

\paragraph{Random seeds and checkpoints.}
Random seeds are applied through PyTorch Lightning's \texttt{seed\_everything}, initializing Python, NumPy, and PyTorch random-number generators. Following the released training recipes (\url{https://github.com/visurg-ai/GEODE}), Stage~1 completion fine-tuning uses seed $23$ (matching the default pix2gestalt/LDM training script), while the positive-boundary predictor $P_+$ and the Stage~2 segmentation decoder both use seed $42$. The $95\%$ confidence intervals in the boundary-coverage analysis (Appendix~\ref{sec:supp_obs1}) are computed from $2{,}000$ instance-bootstrap samples with seed $2027$. Each learned-model entry reported for GEODE and its ablations is obtained from one independent training run with the stated fixed seed. In Table~\ref{tab:comparison}, all evaluated baselines are either run from official code/checkpoints ($*$) or reproduced under the same evaluation protocol ($\dagger$).

Checkpoint selection uses validation metrics only: Stage~1 selects the checkpoint with lowest EMA validation diffusion loss (using the last $1\%$ of the sorted pix2gestalt release for validation), $P_+$ selects the lowest validation loss on COCO-A (released checkpoint at zero-based epoch index $22$, i.e., the $23$rd epoch), and Stage~2 selects the highest EMA validation invisible mIoU on COCO-A (released full-mask-supervised checkpoint at zero-based epoch index $23$, i.e., the $24$th epoch). At test time, per-target DDIM noise is seeded deterministically from each annotation key via $42 + (\mathrm{int}(\mathrm{SHA256}(\mathrm{key})[:8], 16) \bmod (2^{31}-100))$.

\paragraph{Evaluation cohorts and scoring.}
All three real-world benchmarks are scored with identical pixel-pooled dataset-level mIoU (i.e., dataset-level micro IoU in \%) at original image resolution after restoring the known visible mask $m_v$: COCO-A test ($1{,}250$ images, $11{,}390$ valid targets), BSDS-A test ($200$ images, $8{,}638$ valid targets), and KINS test ($7{,}517$ images, $92{,}618$ valid targets). Amodal mIoU aggregates over all valid targets with nonempty $m_v \subseteq m_a$, whereas invisible mIoU aggregates over targets with a nonempty ground-truth occluded region ($m_a \setminus m_v \neq \emptyset$).

\subsection{Network Architectures and Training Objectives}
\label{sec:supp_seg_loss}

\paragraph{Stage 1 (disentangled completion).}
The completion U-Net follows pix2gestalt~\cite{ozguroglu2024pix2gestalt} (\texttt{model\_channels}$=320$, \texttt{channel\_mult}$=[1,2,4,4]$, $8$ attention heads) with $14$ input channels ($5$ noisy joint latent channels $z_t=[z_t^x;z_t^s]$, $4$ observed-image VAE channels $z_v^x$, $4$ visible-mask VAE channels $z_v^m$, and $1$ shape self-conditioning channel) and $5$ output channels ($\hat\epsilon_r\in\mathbb{R}^{4}$, $\hat\epsilon_s\in\mathbb{R}^{1}$). Weights are initialized from the official five-epoch pix2gestalt checkpoint, with the two new SDF input channels zero-initialized. The frozen VAE uses scale factor $s=0.18215$, and global image conditioning uses frozen OpenAI CLIP ViT-L/14. During Stage~1 training, shape self-conditioning feeds a detached one-step clean shape estimate with probability $0.5$ (zero otherwise).

\paragraph{Positive-boundary predictor $P_+$.}
$P_+$ is a $4$-scale residual U-Net with channel widths $64/128/256/512$. It takes the $4$-channel concatenation $[x;\,m_v]$ at $256\times256$ and injects frozen $1024$-channel intermediate features from layer~$17$ of \texttt{DA3MONO-LARGE}~\cite{lin2026depthv3} (run at input resolution $504$, giving a $36\times36$ feature grid) into the stem, bottleneck (\texttt{mid}), and third upsampling block (\texttt{up3}) via additive $1\times1$--GroupNorm--SiLU--$3\times3$ projection blocks. $P_+$ is trained on COCO-A for $24$ epochs with AdamW (lr $1\times10^{-4}$, weight decay $0.01$, effective batch size $128$). Within the $3$-pixel visible-contour band $B=\mathrm{Dilate}(\partial m_v,3)$ constructed in Listing~\ref{lst:bplus_target}, let $y_{\mathrm{soft}}\in[0,1]^{H\times W}$ be the exponential distance-ridge target and $\ell^+$ the predicted logits. For each sample, we compute the band-restricted positive weight
\begin{equation}
w_+ = \mathrm{clip}\!\left(
\frac{|B| - \sum_u y_{\mathrm{soft}}(u)\,B(u)}
{\max\!\left(\sum_u y_{\mathrm{soft}}(u)\,B(u),\,1\right)},\; 1,\; 20
\right),
\end{equation}
weight each pixel by $w(u)=1+(w_+-1)\,y_{\mathrm{soft}}(u)$, and minimize the sum of band-averaged weighted BCE and soft Dice between $\sigma(\ell^+)\cdot B$ and $y_{\mathrm{soft}}$ (with smoothing $10^{-6}$ and unit weights on both terms).

\paragraph{Stage 2 (segmentation mask decoder).}
The decoder $D_{\mathrm{seg}}$ is a $4$-scale U-Net (\texttt{base\_channels}$=64$) taking the $11$-channel input $u_0=[U(\hat z_0^x);\,U(\hat z_0^s);\,U(z_v^x);\,m_v;\,\hat b^+]$ at $256\times256$ and predicting amodal logits $p_a$. It is trained on COCO-A with AdamW (lr $1\times10^{-4}$, weight decay $0.01$, $100$-step linear warm-up followed by cosine decay, effective batch size $128$) with the completion model and $P_+$ frozen. Expanding Eq.~(5) of the main paper, for each sample we compute the negative-to-positive pixel ratio of $m_a$, clip this positive weight to $[1,5]$, and normalize the resulting per-pixel weight map to unit mean per sample. The weighted BCE is computed from the amodal logits $p_a$ and $m_a$, and the soft Dice term is computed from $\sigma(p_a)$ and $m_a$. Their sum ($\lambda_d=1$) trains the decoder to recover the complete object.

\subsection{Inference Protocol, Three-Sample Aggregation, and Computational Cost}
\label{supp:inference}

\paragraph{GEODE-Comp mask readout.}
Without COCO-A supervision, GEODE-Comp decodes the sampled RGB latent $\hat x_{\mathrm{tar}}=\mathcal{D}(\hat z_0^x/s)$ and obtains the amodal mask by taking the union of $m_v$ with pixels whose grayscale intensity in $\hat x_{\mathrm{tar}}$ is at or below $250$ (non-white foreground).

\paragraph{Full GEODE inference and three-sample aggregation.}
Given an RGB image and an aligned binary visible mask, both are resized to $256\times256$ (area interpolation for RGB, nearest-neighbor for $m_v$, encoded as $0/255$ conditioning masks). GEODE runs a single batched $K=8$ deterministic DDIM pass ($\eta=0$, guidance scale $3$, EMA weights) to draw $3$ independently initialized completion proposals, decodes each proposal with $D_{\mathrm{seg}}$ at threshold $\tau=0.5$, and includes the visible mask on the $256\times256$ grid in each sample before aggregation.

Let $p\in\{0,\frac{1}{3},\frac{2}{3},1\}$ denote the fraction of the three samples predicting foreground at a pixel on the $256\times256$ model grid. Using positive-boundary-gated aggregation (\texttt{adaptive} in the released code), we threshold $\hat b^+$ within the $3$-pixel contour band at $0.6$:
\begin{equation}
B^+ = (\hat b^+ \ge 0.6) \cap \mathrm{Dilate}(\partial m_v, 3),
\end{equation}
and define a boundary-proximity support map
\begin{equation}
q = \min\!\left(1,\; \frac{d_V + 2}{d_{B^+} + 2}\right),
\end{equation}
where $d_V$ and $d_{B^+}$ are Euclidean distance transforms to $m_v$ and $B^+$ on the $256\times256$ grid ($q=0$ when $B^+=\emptyset$). Pixels are retained when $p\,q > 0.5$: a $2/3$ sample agreement requires $q > 0.75$ (strong proximity to $B^+$), whereas unanimous $3/3$ agreement requires $q > 0.5$. The resulting binary mask is projected back to the original image grid via nearest-neighbor resizing and unioned with the native-resolution visible mask $m_v$.

\paragraph{Inference runtime and memory.}
Measured on a single NVIDIA H200 GPU ($256\times256$ input, DA3 at resolution $504$, $3$ batched samples, $K=8$ DDIM steps, EMA weights; $20$ timed COCO-A test instances after $3$ warm-ups), end-to-end GEODE inference takes $497.8$~ms/instance on average (median $496.8$~ms, $95$th percentile $521.0$~ms) with $7.33$~GiB peak allocated CUDA memory ($7.73$~GiB reserved). The main computational components are batched $3$-sample $8$-step DDIM sampling ($231.0$~ms) and DA3 feature extraction ($110.4$~ms), while RGB VAE decoding ($16.4$~ms), CLIP/VAE conditioning ($19.5$~ms), the mask decoder ($8.1$~ms), positive-boundary prediction ($6.9$~ms), and resizing/aggregation ($3.0$~ms) contribute smaller fractions (the remaining $102.1$~ms accounts for EMA context switching, host transfers, and cache management).

\subsection{Pre-Processing Code}
\label{supp:preprocessing}

Two pre-processing steps are specific to GEODE: constructing the Stage~1 latent shape target $z_0^s=\gamma\mathcal{P}(\mathrm{SDF}(m_a))$ and constructing the supervision target for the positive-boundary predictor $P_+$ from $(m_v,m_a)$. Listings~\ref{lst:sdf_target} and~\ref{lst:bplus_target} reproduce both as implemented in the released codebase.

Note the distinction between the \emph{analysis/evaluation} definition of $b^+$ in Sec.~\ref{ob:1} and Appendix~\ref{sec:supp_obs1}---$b^+=\partial m_v\cap\mathrm{Dilate}(m_o,4)$, an inner-contour subset with a $4$-pixel tolerance for rasterization robustness---and the \emph{training supervision} target for $P_+$ in Listing~\ref{lst:bplus_target}: the first $1$-pixel ring immediately outside $m_v$ that falls in the occluded region (\texttt{hard}), converted into a continuous exponential distance ridge (\texttt{soft}, decay $\tau_{\mathrm{decay}}=2.5$) restricted to the $3$-pixel band around $\partial m_v$ (\texttt{band}) on which the $P_+$ loss is computed. All remaining pre-processing is standard: images and masks are resized to $256\times256$, and the pix2gestalt occlusion pairs are consumed in their released form.

\begin{listing}[tb]%
\caption{Stage~1 latent shape target $z_0^s=\gamma\mathcal{P}(\mathrm{SDF}(m_a))$, with $\gamma=4$.}%
\label{lst:sdf_target}%
\begin{lstlisting}[language=Python,numbers=none,xleftmargin=0pt]
import numpy as np, torch
import torch.nn.functional as F
from scipy.ndimage import (
    distance_transform_edt)

# mask: [B,1,H,W] in {0,1}
def binary_to_sdf(mask):
    B, _, H, W = mask.shape
    m = mask.detach().cpu().numpy()
    m = m[:, 0] > 0.5
    sdf = np.empty((B, H, W), np.float32)
    for b in range(B):
        neg = ~m[b]
        d_in = distance_transform_edt(m[b])
        d_out = distance_transform_edt(neg)
        # >0 inside, scaled by height
        sdf[b] = (d_in - d_out) / H
    sdf = torch.from_numpy(sdf[:, None])
    return sdf.to(mask)

def shape_latent_target(
        amodal, hw=(32, 32), gamma=4.0):
    sdf = binary_to_sdf(amodal)
    sdf = F.adaptive_avg_pool2d(sdf, hw)
    return sdf * gamma
\end{lstlisting}
\end{listing}

\begin{listing}[tb]%
\caption{Supervision target for the positive-boundary predictor $P_+$.}%
\label{lst:bplus_target}%
\begin{lstlisting}[language=Python,numbers=none,xleftmargin=0pt]
import numpy as np
from scipy.ndimage import (
    distance_transform_edt,
    binary_dilation, binary_erosion)

def disk(r):
    yy, xx = np.mgrid[-r:r+1, -r:r+1]
    return (xx*xx + yy*yy <= r*r)

# one-pixel inner contour
def boundary(mask):
    eroded = binary_erosion(
        mask, structure=disk(1),
        border_value=0)
    return mask & ~eroded

def bplus_supervision(
        visible, amodal, band_r=3, tau=2.5):
    mv = visible > 0.5
    # enforce m_v subset m_a
    ma = (amodal > 0.5) | mv
    ring = binary_dilation(
        mv, structure=disk(1))
    ring = ring & ~mv
    hard = ring & ma  # first occluded ring
    contour = boundary(mv)
    band = binary_dilation(
        contour, structure=disk(band_r))
    if not hard.any():
        zero = np.zeros_like(mv, np.float32)
        return hard, zero, band
    d = distance_transform_edt(~hard)
    d = d.astype(np.float32)
    # loss is computed on the band only
    soft = np.exp(-d / tau) * band
    return hard, soft, band
\end{lstlisting}
\end{listing}

\FloatBarrier
\section{Details of the Motivating Analysis}
\label{supp:analysis}

The main paper makes two observations about occlusion (Sec.~\ref{sec:motivating_analysis}): the occluded part attaches to a localized piece of the visible contour, the positive boundary $b^+$ (``where'', Sec.~\ref{ob:1}), and how far it extends beyond that contour varies widely from object to object (``how far'', Sec.~\ref{ob:2}). Appendices~\ref{sec:supp_obs1}--\ref{sec:supp_encoder_zoo} detail the first observation, and Appendices~\ref{sec:supp_obs3}--\ref{sec:supp_error_isolation} detail the second.

\subsection{Boundary Definitions and Occluded-Region Coverage}
\label{sec:supp_obs1}

Supporting Sec.~\ref{ob:1}, we state the formal definition of the positive boundary $b^+$ used in our empirical analysis and show that the occluded region is covered primarily by the outward neighborhood of $b^+$ rather than by that of the remaining visible contour $b^-$.

Let $m_v,m_a\in\{0,1\}^{H\times W}$ denote the visible and amodal masks, with $m_v\leq m_a$, and let $m_o=m_a\setminus m_v$ be the occluded region. We denote the visible contour by $\partial m_v$. Samples with $m_o=\emptyset$ are excluded. At the $256\times256$ analysis resolution, the visible contour is partitioned using a four-pixel tolerance:
\begin{equation}
b^+=\partial m_v\cap\mathrm{Dilate}(m_o,4),
\qquad
b^-=\partial m_v\setminus b^+.
\end{equation}
A strict adjacency test would miss contour pixels that are geometrically adjacent to $m_o$ but separated by one or two pixels after rasterization, or by thin gaps between independently annotated masks. Four pixels at $256\times256$ is large enough to absorb these artifacts and small enough not to mark contour segments that are genuinely far from $m_o$. For $p\in b^+$, the local extent descriptor $e(p)=\mathrm{dist}(p,\partial m_a)$ measures separation to the nearest amodal contour. It is a local thickness descriptor, not a ray distance along a prescribed normal.

\begin{figure}[t]
  \centering
  \includegraphics[width=\linewidth]{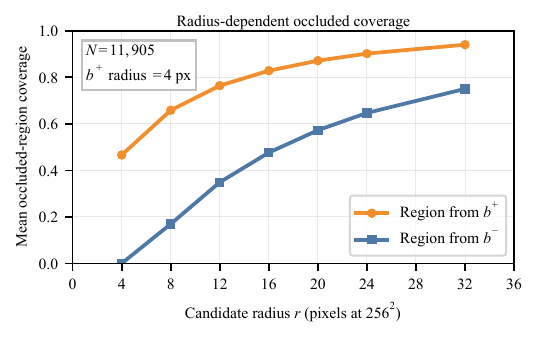}
  \caption{Boundary-conditioned coverage of the occluded region. Radius-dependent per-instance macro coverage on COCO-A. The positive boundary uses a four-pixel tolerance at $256\times256$. Shaded bands are $95\%$ instance-bootstrap confidence intervals.}
  \label{fig:supp_obs1_coverage}
\end{figure}

For a visible-contour subset $b$, define its outward candidate region and occluded-region coverage as
\begin{equation}
S_r(b)=\mathrm{Dilate}(b,r)\setminus m_v,\;
\mathrm{Coverage}_r(b)=\frac{|m_o\cap S_r(b)|}{|m_o|}.
\end{equation}
Positive boundaries occupy a localized subset of the contour: the mean and median values of $|b^+|/|\partial m_v|$ are $0.4501$ and $0.4363$, respectively. Figure~\ref{fig:supp_obs1_coverage} reports per-instance macro coverage on $11{,}905$ COCO-A training instances. The outward morphological support induced by $b^+$ covers substantially more of $m_o$ than the support induced by $b^-$ across a range of radii. The sparsity of $b^+$ and its radius-dependent coverage suggest that amodal completion should be modeled as a directional expansion gated by boundary type, rather than as a uniform expansion around the entire visible contour. At the same time, the extent distribution is broad, with a median of $11$px and a $90$th percentile of $55$px, indicating that positive-boundary location alone does not determine where completion should stop.

\subsection{Predicting the Positive Boundary: Geometry Input and Metric}
\label{sec:supp_obs2_metrics}

Supporting Sec.~\ref{ob:1}, we describe the geometry input provided to the positive-boundary predictor and the tolerance-based F1 metric used to evaluate predicted $\hat b^+$.

\paragraph{DA3 depth descriptor.}
Let $d\in\mathbb{R}^{H\times W}$ be the monocular depth map predicted by DA3~\cite{lin2026depthv3} (\texttt{DA3MONO-LARGE}, processed at resolution $504$) and resized to the $256\times256$ input resolution. We first normalize it independently for each image:
\begin{equation}
\tilde d
=
\frac{1}{5}\operatorname{clip}\!\left(
\frac{d-\operatorname{med}(d)}
{\max\!\left(\operatorname{MAD}(d),10^{-4}\right)},
-5,5
\right),
\end{equation}
where $\operatorname{MAD}(d)=\operatorname{med}(|d-\operatorname{med}(d)|)$. This robust normalization removes the arbitrary shift and scale of monocular depth while limiting extreme values. We then compute horizontal and vertical gradients $g_x$ and $g_y$ using $3\times3$ Sobel filters scaled by $1/8$, and form the image-space normal proxy
\begin{equation}
\boldsymbol n
=
\frac{(-g_x,-g_y,1)}
{\sqrt{g_x^2+g_y^2+1}}.
\end{equation}
The resulting six-channel DA3 depth descriptor is
\begin{equation}
g_{\mathrm{depth}}
=
[\tilde d;\,g_x;\,g_y;\,n_x;\,n_y;\,n_z].
\end{equation}
Before fusion, $g_{\mathrm{depth}}$ is bilinearly resized to the $36\times36$ spatial grid of the DA3 layer-$17$ intermediate features. Its six channels occupy the first six slots of the fixed $1024$-channel geometry input, and the remaining slots are filled with zeros. The no-geometry condition uses zeros for all slots, whereas the DA3-feature condition uses all $1024$ channels. Thus, all three conditions share the exact same trainable predictor architecture and parameter count; only the input geometry representation changes.

\paragraph{Positive-boundary metric.}
For positive-boundary evaluation, we binarize the predicted boundary probability map within the visible-contour band. A predicted boundary pixel counts as correct when it lies within $\tau_{\mathrm{tol}}=2$ pixels of the ground-truth $b^+$ at the $256\times256$ evaluation resolution. Conversely, a ground-truth $b^+$ pixel is recalled when it lies within $\tau_{\mathrm{tol}}=2$ pixels of the predicted boundary. Let $\mathrm{dist}(p,b)=\min_{q\in b}\lVert p-q\rVert_2$. The tolerance-aware precision, recall, and F1 are
\begin{align}
P_{\tau_{\mathrm{tol}}}
&=
\frac{|\{p\in\hat b^+:\mathrm{dist}(p,b^+)\leq\tau_{\mathrm{tol}}\}|}{|\hat b^+|},
\\
R_{\tau_{\mathrm{tol}}}
&=
\frac{|\{q\in b^+:\mathrm{dist}(q,\hat b^+)\leq\tau_{\mathrm{tol}}\}|}{|b^+|},
\\
F1_{\tau_{\mathrm{tol}}}
&=
\frac{2 P_{\tau_{\mathrm{tol}}} R_{\tau_{\mathrm{tol}}}}{P_{\tau_{\mathrm{tol}}} + R_{\tau_{\mathrm{tol}}}}.
\end{align}
The score lies in $[0,1]$, where $1$ indicates that predicted and ground-truth boundaries match within two pixels and $0$ indicates no match (an empty prediction is assigned $F1_{\tau_{\mathrm{tol}}}=0$). The metric is computed per instance (over instances with nonempty ground-truth $b^+$) and macro-averaged over the COCO-A validation split, yielding $0.776$ (no geometry), $0.852$ (DA3 depth descriptor), and $0.878$ (frozen DA3 intermediate features), as summarized in Sec.~\ref{ob:1} and Figure~\ref{fig:boundary_cues}.

\subsection{Choosing a Depth-Foundation Encoder}
\label{sec:supp_encoder_zoo}

Supporting Sec.~\ref{ob:1}, this study explains why we build the boundary predictor on a depth-foundation encoder rather than a low-level, reconstruction, or purely semantic one.

Our motivation begins with an ordered geometric cue: relative depth helps determine whether the target continues behind a neighboring surface and therefore provides evidence for $b^+$. We select DA3~\cite{lin2026depthv3} as a modern depth estimator, but do not base this choice on the claim that DA3 uniquely dominates every high-level encoder. Instead, we compare representation families under a common downstream protocol: low-level (RGB, Sobel edges), reconstruction (SD-VAE~\cite{rombach2022high}), semantic (SAM-ViT-B~\cite{kirillov2023segment}, DINOv2-Large~\cite{oquab2024dinov2}), and geometry (DA3MONO-LARGE~\cite{lin2026depthv3}, Depth Anything V2-Large~\cite{yang2024depthv2}). Features from each frozen encoder are mapped by the same learned $1\times1$ projection to $64$ channels on a $64\times64$ grid and concatenated with $m_v$. The same lightweight U-Net is then trained for amodal-mask prediction for $15$ epochs on $2{,}500$ COCO-A training images and evaluated on a fixed $800$-image held-out validation subset ($4{,}812$ instances) with seed $42$ and threshold $0.5$. We report amodal IoU (A-IoU), occluded/invisible IoU (O-IoU), and occluded-region recall ($\mathrm{OccRecall}=|\hat m_a\cap m_o|/|m_o|$).

\begin{table}[t]
\centering
\small
\setlength{\tabcolsep}{3pt}
\begin{tabular}{llccc}
\toprule
Frozen input & Family & A-IoU $\uparrow$ & O-IoU $\uparrow$ & OccRecall $\uparrow$ \\
\midrule
RGB       & Low-level      & 0.729 & 0.371 & 0.528 \\
Edges     & Low-level      & 0.721 & 0.366 & 0.552 \\
VAE       & Reconstruction & 0.717 & 0.350 & 0.530 \\
SAM       & Semantic       & 0.787 & 0.497 & 0.661 \\
DINOv2    & Semantic       & \textbf{0.803} & 0.520 & 0.673 \\
DA3       & Geometry       & 0.794 & 0.518 & \textbf{0.715} \\
DAV2      & Geometry       & 0.801 & \textbf{0.525} & 0.690 \\
\bottomrule
\end{tabular}
\caption{Frozen representations evaluated with an identical trained lightweight decoder on $800$ held-out COCO-A validation images ($4{,}812$ instances). All rows use the same $1\times1$ projection, decoder, data, optimization, threshold ($0.5$), and seed ($42$). The four high-level encoders are evaluated at matched input resolutions ($512$ for DA3 and $518$ for SAM, DINOv2, and DAV2) before projecting to the shared $64\times64$ grid.}
\label{tab:supp_encoder_zoo}
\end{table}

As shown in Table~\ref{tab:supp_encoder_zoo}, the family-level trend is more informative than small differences between individual encoders. The two geometry encoders~\cite{lin2026depthv3,yang2024depthv2} perform similarly to each other and close to DINOv2~\cite{oquab2024dinov2} (which shares the same Vision Transformer backbone family), while improving over SAM~\cite{kirillov2023segment}. All high-level encoders substantially exceed RGB and edge inputs, and VAE~\cite{rombach2022high} reconstruction features are similarly weak. DINOv2, DA3, and DAV2 have comparable overlap, while DA3 attains the highest OccRecall ($0.715$). We therefore select DA3 based on a chain of evidence rather than an encoder leaderboard: the motivating cue is relative depth, geometry-family representations are strongest on occluded-region recovery, DA3 is a state-of-the-art depth estimator, and Sec.~\ref{ob:1} directly verifies that its features recover $b^+$. The final decoder consumes the predicted $\hat b^+$ map rather than raw DA3 intermediate features.

\subsection{An Explicit SDF Preserves Local Extent After Downsampling}
\label{sec:supp_obs3}

Supporting Sec.~\ref{ob:2}, this analysis shows that once a latent cell lies entirely inside an object, a pooled binary mask saturates and stops changing, whereas a pooled SDF continues to vary with distance to the amodal contour.

Stage~1 represents a $256\times256$ shape on a $32\times32$ latent grid, so each latent location summarizes an $8\times8$ input-space cell. For a sampled positive-boundary pixel $p\in b^+$, let $C(p)$ denote the cell containing $p$, and let $e(p)=\mathrm{dist}(p,\partial m_a)$ be its full-resolution local extent. We ask a narrow question of representation \emph{fidelity}: after downsampling, does the value stored at $C(p)$ still distinguish different values of $e(p)$? The single-channel binary and SDF states are read as raw pooled scalars, while the four-channel appearance state $z_0^x=s\mathcal{E}(x_{\mathrm{tar}})$ (using the deterministic VAE posterior mean to isolate representational content from sampling noise), which has no natural scalar reading, is given a fitted ridge readout. No state is given a predictor tuned to extract extent from it, and ground-truth $p$ is used only to select the cell for this analysis.

For a binary amodal mask, the downsampled value is simply the foreground fraction within the cell:
\begin{equation}
q_{\mathrm{bin}}(p)
=
\frac{1}{|C(p)|}
\sum_{u\in C(p)} m_a(u),
\qquad q_{\mathrm{bin}}(p)\in[0,1].
\end{equation}
Once $C(p)$ lies entirely inside the complete object, $q_{\mathrm{bin}}(p)=1$. Moving the amodal contour farther from $p$ then changes $e(p)$ but leaves the binary value unchanged, collapsing distinct local extents to the same latent value. For the SDF, we instead pool signed distances to the amodal contour (identical to $z_0^s$ up to the positive constant scale $\gamma=4$, which preserves rank correlation):
\begin{equation}
q_{\mathrm{sdf}}(p)
=
\frac{1}{|C(p)|}
\sum_{u\in C(p)}\mathrm{SDF}(m_a)(u).
\end{equation}
The SDF values continue to change as the amodal contour moves away, even when every pixel in $C(p)$ remains foreground.

We evaluate this effect on $172{,}262$ sampled $b^+$ pixels from $1{,}000$ whole-object instances of the pix2gestalt occlusions release~\cite{ozguroglu2024pix2gestalt}. We use this release rather than COCO-A because the appearance state $z_0^x=s\mathcal{E}(x_{\mathrm{tar}})$ requires the un-occluded whole-object RGB $x_{\mathrm{tar}}$, which is available under synthetic occlusions but not in real-world datasets. We rank these $b^+$ pixels by $e(p)$ and divide them into three equally sized extent groups. Within each group $t$, we compute
\begin{equation}
\rho_{r,t}=\operatorname{Spearman}\!\left(\{q_r(p)\}_{p\in t},\{e(p)\}_{p\in t}\right),
\; r\in\{\mathrm{bin},\mathrm{sdf}\}.
\end{equation}
Computing correlation within each group tests whether a representation can order similar extents, rather than benefiting only from the easy separation between broadly short and long cases.

\begin{table}[t]
\centering
\setlength{\tabcolsep}{2pt}
\begin{tabular}{lcccc}
\toprule
Extent group & Occupancy & Binary $\rho$ & SDF $\rho$ & Appearance $\rho$ \\
\midrule
Shortest third  & 0.748 & 0.623 & 0.655 & 0.228 \\
Middle third    & 0.999 & 0.171 & \textbf{0.871} & $-0.071$ \\
Longest third   & 1.000 & --    & \textbf{0.978} & $-0.006$ \\
\bottomrule
\end{tabular}
\caption{Local extent preservation after $8\times$ pooling ($172$K $b^+$ pixels, pix2gestalt release). Mean occupancy is the foreground fraction of the latent cell containing $p\in b^+$. Binary $\rho$ and SDF $\rho$ are within-group Spearman correlations of raw pooled scalars $q_{\mathrm{bin}},q_{\mathrm{sdf}}$ with $e(p)$. Appearance $\rho$ is an instance-disjoint ridge readout of the four-channel deterministic VAE latent $z_0^x$. ``--'': occupancy is constant ($=1$) for every $b^+$ cell in this group, so its correlation is undefined.}
\label{tab:obs3_sdf_binary}
\end{table}

As reported in Table~\ref{tab:obs3_sdf_binary}, mean binary occupancy in the longest-extent group is already $1.000$: every sampled cell is fully interior, so $q_{\mathrm{bin}}$ is constant and its within-group correlation with $e(p)$ is undefined (marked ``--''). The pooled SDF instead retains the ordering with $\rho=0.978$. The appearance state fails in a different way: an instance-disjoint ridge readout of the four-channel $z_0^x$ cell recovers $e(p)$ only weakly ($\rho\approx0.13$ overall) and not at all in the longest group ($\rho\approx0$), and even a $3\times3$-cell context leaves that group at $\rho\approx0$. This result concerns representation fidelity after downsampling: given a positive-boundary location, an explicit SDF preserves local distance-to-contour information that the appearance state carries only implicitly and that the binary cell loses. It does not claim that SDF predicts $b^+$ or infers the complete shape by itself.

\subsection{Separating ``Where'' From ``How Far'' With Controlled Probes}
\label{sec:supp_error_isolation}

\begin{figure*}[t]
  \centering
  \includegraphics[width=0.94\textwidth]{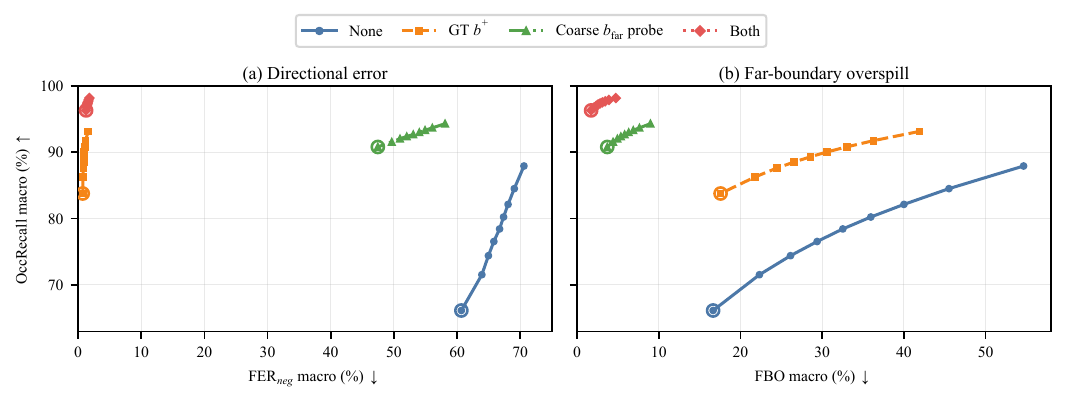}
  \caption{OccRecall--error operating curves for the controlled target-derived probes. We sweep the mask threshold from $0.1$ to $0.9$ and report per-instance macro metrics. Open circles mark the validation-selected threshold $0.9$. The ideal operating region is upper left in both panels. (a) Conditions containing $b^+$ selectively suppress directional $\mathrm{FER}_{neg}$, whereas None and coarse $b_{\mathrm{far}}$ retain substantial wrong-direction expansion. (b) Conditions containing the coarse $b_{\mathrm{far}}$ probe selectively suppress FBO, whereas None and $b^+$ stop too late.}
  \label{fig:supp_obs2_operating}
\end{figure*}

Supporting Sec.~\ref{ob:2}, this diagnostic explains why the two constraints identified in the main paper enter GEODE in different forms. The positive boundary has a direct counterpart in the model, namely the predicted map $\hat b^+$ that the decoder receives. The far boundary has none, and cannot have one: knowing $b_{\mathrm{far}}$ is equivalent to knowing where the object stops, so a module trained to predict it from $(x,m_v)$ would already have to solve amodal segmentation, and conditioning that same prediction on its output would be circular. Stopping information must therefore enter from a source other than direct observation; in GEODE, that source is the generative completion proposal, which produces a whole-object shape from diffusion priors learned over object appearance and structure. What remains is to test whether stopping information is genuinely distinct from positive-boundary localization, or whether accurate $b^+$ information would already prevent stopping too late.

We use a target-derived factorial diagnostic on COCO-A to test whether wrong-direction expansion and stopping overshoot are distinct failure modes. This is not an inference setting, and higher mask overlap in this diagnostic is not evidence that target-derived inputs constitute a practical completion method. We use the intervention solely to ask whether adding one type of geometric information selectively suppresses one prespecified error while leaving the other unresolved.

The first probe is a soft map derived from the ground-truth positive boundary $b^+$. To perturb stopping information separately, we define the part of the amodal contour away from the visible contour as
\begin{equation}
b_{\mathrm{far}}
=
\partial m_a\setminus\mathrm{Dilate}(\partial m_v,2),
\end{equation}
and construct the coarse $b_{\mathrm{far}}$ probe
\begin{equation}
c_{\mathrm{far}}(u)
=
\operatorname{Coarsen}_{8}\!\left[
1-\min\!\left(\frac{\mathrm{dist}(u,b_{\mathrm{far}})}{8},1\right)
\right],
\end{equation}
where $\operatorname{Coarsen}_{8}$ denotes bilinear $8\times$ downsampling followed by upsampling to the $256\times256$ input resolution. The eight-pixel truncation removes long-range distances, and the field is unsigned: pixels at the same distance on opposite sides of $b_{\mathrm{far}}$ have the same value, so it does not identify which side belongs to the object. Combined with $8\times$ spatial coarsening, $c_{\mathrm{far}}$ cannot be thresholded into the target amodal mask; it serves strictly as a coarse stopping probe, never as a mask representation, predicted subtask, or input to GEODE.

A fixed lightweight network predicts the occluded region $\hat m_o$ from the image and $m_v$ (forming $\hat m_a = m_v \cup \hat m_o$). Its six-channel input stem contains RGB, $m_v$, and two fixed probe slots holding either zeros or the target-derived probes, yielding four controlled conditions: None, $b^+$, coarse $b_{\mathrm{far}}$, and Both, all sharing identical architecture, data, and optimization.

We measure occluded-region recall $\mathrm{OccRecall}=|\hat m_a\cap m_o|/|m_o|$ alongside the two failure modes separately. Let $F=\hat m_a\setminus m_a$ denote false-expansion pixels, and let $\pi_{\partial m_v}(u)$ be the nearest pixel to $u$ on $\partial m_v$. Wrong-direction expansion is measured by
\begin{equation}
\mathrm{FER}_{neg}
=
\frac{|\{u\in F:\pi_{\partial m_v}(u)\in b^-\}|}{|F|},
\end{equation}
which captures the fraction of false expansion attributed to unsupported visible-contour segments $b^-$. Stopping overshoot is measured in a fixed exterior band beyond the far amodal boundary,
\begin{equation}
\begin{split}
R_{\mathrm{far}} = \bigl\{u \notin m_a :\; & \mathrm{dist}(u,m_a)\leq r,\\
& \mathrm{dist}(u,m_a)+\delta < \mathrm{dist}(u,m_v)\bigr\},
\end{split}
\end{equation}
with $r=8$ pixels and $\delta=1$ pixel. We report far-boundary overspill
\begin{equation}
\mathrm{FBO}=\frac{|\hat m_a\cap R_{\mathrm{far}}|}{|R_{\mathrm{far}}|}.
\end{equation}
Unlike $\mathrm{FER}_{neg}$, FBO measures predicted occupancy immediately past the far amodal boundary and thus diagnoses stopping too late.

As shown in Figure~\ref{fig:supp_obs2_operating}, the selective effects persist across operating points. Most directly, the $b^+$ and coarse-$b_{\mathrm{far}}$ conditions overlap at approximately $91$--$93\%$ OccRecall. Within this matched-recall range, $b^+$ reduces directional $\mathrm{FER}_{neg}$ to $1.2$--$1.6\%$ but retains $36.3$--$41.9\%$ FBO. The coarse $b_{\mathrm{far}}$ probe shows the reverse pattern: $47.5$--$54.0\%$ directional $\mathrm{FER}_{neg}$ but only $3.7$--$6.3\%$ FBO. The Both condition suppresses both errors simultaneously, reaching $1.3$--$1.8\%$ $\mathrm{FER}_{neg}$ and $1.7$--$4.7\%$ FBO at $96.3$--$98.2\%$ OccRecall.

This double dissociation is the only conclusion we draw from the diagnostic: $b^+$ information repairs where completion attaches but does not prevent stopping too late, whereas the coarse $b_{\mathrm{far}}$ probe repairs stopping overshoot but does not determine attachment location. GEODE never receives $b_{\mathrm{far}}$ or $c_{\mathrm{far}}$; instead, Stage~1 infers a complete-shape proposal from observable conditions, and Stage~2 uses predicted $\hat b^+$ to anchor that proposal to the visible contour.

\FloatBarrier
\section{Additional Experimental Analysis}
\label{supp:exp}

These experiments support design choices from Sec.~\ref{sec:experiments}: how geometry is fed to the mask decoder (Appendix~\ref{sec:supp_geometry_interface}), why the amodal mask is read from the learned decoder rather than thresholded directly from the SDF channel (Appendix~\ref{supp:sdf_readout}), and how shape features are injected into appearance denoising during completion (Appendix~\ref{supp:film_vs_concat}).

\subsection{Predicted Positive Boundary Versus Direct Geometry Feature Fusion}
\label{sec:supp_geometry_interface}

Supporting Sec.~\ref{sec:experiments} (\emph{Why predict $b^+$ instead of fusing geometry features?}), we compare two ways of exposing the same frozen DA3 backbone (\texttt{DA3MONO-LARGE}, layer~$17$, $1024$ channels) to the amodal mask decoder. Thus, this is a controlled comparison of geometry interfaces rather than a comparison between using and discarding DA3.

\paragraph{Mask-conditioned DA3 feature-adaptation baseline.}
To control for both DA3 pretraining and visible-mask conditioning under the final $K=8$ configuration, we construct a \emph{mask-conditioned DA3 adapter} that uses the exact same $4$-scale residual U-Net trunk and \texttt{GeometryFuse} blocks as $P_+$ (channel widths $64/128/256/512$, receiving RGB, $m_v$, and frozen $1024$-channel DA3 features), but replaces the boundary prediction head with a $1\times1$ convolution outputting an unconstrained $32$-channel continuous feature map. This $32$-channel tensor replaces the $1$-channel $\hat b^+$ slot at the segmentation decoder input (giving $42$ input channels total). Both the adapter and decoder are trained jointly from scratch on COCO-A using $\mathcal{L}_{\mathrm{seg}}$ (no boundary supervision) with the same frozen completion model, $K=8$ DDIM steps, guidance scale $3$, EMA weights, and seed $42$.

\begin{table}[t]
\centering
\small
\setlength{\tabcolsep}{4pt}
\begin{tabular}{lcc}
\toprule
Geometry interface & Amodal & Invisible \\
\midrule
\multicolumn{3}{l}{\emph{Final setting ($K=8$, CFG $3$, EMA)}} \\
Adapted DA3 features ($m_v$-cond.) & 90.93 & 73.31 \\
Predicted $\hat b^+$ (GEODE) & \textbf{91.61} & \textbf{73.80} \\
\midrule
\multicolumn{3}{l}{\emph{Pilot setting ($K=10$, CFG $2$, no EMA)}} \\
Direct DA3 feature injection & 89.70 & 69.19 \\
Predicted $\hat b^+$ & \textbf{90.10} & \textbf{72.10} \\
\bottomrule
\end{tabular}
\caption{Predicted $\hat b^+$ versus direct geometry-feature interfaces on COCO-A test (dataset-level mIoU, \%). Top block: final $K=8$ setup comparing GEODE against the mask-conditioned $32$-channel DA3 feature-adaptation baseline (Sec.~\ref{sec:experiments}). Bottom block: earlier controlled pilot ($K=10$ DDIM steps, guidance $2.0$, without EMA) comparing intermediate-block injection of frozen $1024$-channel DA3 features against concatenating predicted $\hat b^+$.}
\label{tab:supp_geometry_interface}
\end{table}

As summarized in Table~\ref{tab:supp_geometry_interface} (top block), predicting $\hat b^+$ improves over the mask-conditioned DA3 feature-adaptation baseline on both metrics: $+0.68$~pp in amodal mIoU ($90.93 \to 91.61$) and $+0.49$~pp in invisible mIoU ($73.31 \to 73.80$), while compressing the geometry interface into a single inspectable attachment channel. For completeness, Table~\ref{tab:supp_geometry_interface} (bottom block) also records our earlier controlled pilot ($K=10$ DDIM steps, guidance $2.0$, without EMA), where projecting and injecting frozen $1024$-channel DA3 features into intermediate decoder blocks yielded $89.70/69.19$ compared with $90.10/72.10$ ($+0.40/\!+\!2.91$~pp) when replacing that interface with predicted $\hat b^+$. Both comparisons confirm that converting DA3 features into an explicit positive-boundary map is more effective than fusing high-dimensional geometry tensors directly.

\subsection{Reading the Mask From the Decoder, Not by Thresholding the Shape Channel}
\label{supp:sdf_readout}

The shape (SDF) channel $\hat z_0^s$ is an \emph{intermediate} signal: it guides completion through FiLM and is passed to the decoder as evidence, rather than serving as the final segmentation output. To verify this, we skip the learned decoder and read the amodal mask directly from the generated SDF channel using the same upsampling-and-sigmoid readout as in Stage~1's auxiliary loss (Sec.~\ref{sec:training}): we bilinearly upsample $\hat z_0^s$ from $32\times32$ to $256\times256$ and apply a sigmoid to obtain $\hat m_s = \sigma(\mathrm{Upsample}(\hat z_0^s))$, where probability $0.5$ corresponds to the SDF zero-level set $\hat z_0^s=0$.

Thresholding $\hat m_s$ at $0.5$ gives only $82.48$ amodal and $52.95$ invisible mIoU on COCO-A (at best $54.34$ invisible mIoU over a threshold sweep across $[0.1,0.9]$). This trails both RGB-thresholded GEODE-Comp ($83.93/54.98$) and all learned-decoder variants: even the RGB-only decoder without the shape channel or $\hat b^+$ reaches $85.03/57.68$, adding the shape channel raises it to $86.29/59.19$, and full GEODE reaches $91.61/73.80$ (Table~\ref{tab:core_components}). Three reasons explain this gap:

\begin{itemize}
\item \textbf{Resolution.} The shape channel lives on the $32\times32$ latent grid. Upsampling and thresholding it at $256\times256$ produces blocky boundaries and drops thin occluded slivers, resulting in low boundary quality (amodal boundary-F1 of $0.33$). The learned decoder, like the VAE decoder used for the RGB latent, restores full-resolution edges.
\item \textbf{Calibration.} The shape channel is trained as a denoising and conditioning target, not as a calibrated segmentation output. Its zero level set ($\hat m_s=0.5$) is not aligned to the true amodal boundary, so direct thresholding inherits generation error without learned correction and is highly threshold-sensitive: invisible mIoU swings from $37.2$ to $54.3$ as the threshold on $\hat m_s$ varies from $0.1$ to $0.9$.
\item \textbf{Missing evidence.} Direct thresholding uses the generated shape alone. The decoder additionally fuses the observed-image latent $z_v^x$, the visible mask $m_v$, and the predicted positive boundary $\hat b^+$, none of which are present in $\hat z_0^s$.
\end{itemize}

These three points are precisely the roles the learned decoder is designed to fill. Note that this answers a different question from Appendix~\ref{sec:supp_obs3}: Appendix~\ref{sec:supp_obs3} establishes that an SDF is a better target for storing extent through the latent bottleneck, whereas this experiment shows that the generated SDF should be decoded alongside observation and boundary cues rather than thresholded directly.

\subsection{Injecting Shape Into Appearance: FiLM Versus Concatenation}
\label{supp:film_vs_concat}

This completion-stage ablation evaluates how shape features should modulate appearance denoising in Stage~1. Our disentangled completion module routes shape-head features $h_s$ into the RGB head through FiLM (Eq.~(1)). To test whether the injection mechanism matters, we compare FiLM against plain feature concatenation while keeping the same shape branch and reading out masks via RGB thresholding, as in zero-shot GEODE-Comp.

\begin{table}[t]
\centering
\small
\setlength{\tabcolsep}{4pt}
\begin{tabular}{lcc}
\toprule
Completion variant (zero-shot) & Amodal & Invisible \\
\midrule
No shape branch (pix2gestalt) & 81.75 & 52.22 \\
Shape branch + concatenation  & 83.13 & 52.71 \\
Shape branch + FiLM (GEODE-Comp) & \textbf{83.93} & \textbf{54.98} \\
\bottomrule
\end{tabular}
\caption{Shape-to-appearance injection ablation on COCO-A test (dataset-level mIoU, \%, zero-shot RGB-thresholded masks).}
\label{tab:supp_film_concat}
\end{table}

As shown in Table~\ref{tab:supp_film_concat}, replacing FiLM with plain concatenation lowers amodal/invisible mIoU from $83.93/54.98$ to $83.13/52.71$, while both remain above the no-shape-branch pix2gestalt baseline ($81.75/52.22$). The FiLM connection is therefore the more effective mechanism for routing shape into appearance, as multiplicative modulation makes the appearance head's dependence on the current shape estimate explicit. Note that this ablation isolates the shape-to-appearance fusion mechanism; as noted in Sec.~\ref{sec:experiments}, Table~\ref{tab:core_components} evaluates the full SDF-guided completion stage (including shape self-conditioning and the noise-weighted auxiliary loss) as a unified module.

\end{document}